\documentclass[letterpaper, 10pt, journal, twoside]{IEEEtran}

\usepackage{amsmath,amsfonts}
\usepackage{algorithmic}
\usepackage{algorithm}
\usepackage{array}
\usepackage[caption=false,font=normalsize,labelfont=sf,textfont=sf]{subfig}
\usepackage{textcomp}
\usepackage{stfloats}
\usepackage{url}
\usepackage{verbatim}
\usepackage{graphicx}
\usepackage{cite}
\usepackage{amssymb}
\usepackage{booktabs}
\usepackage{makecell}
\usepackage[dvipsnames]{xcolor}
\usepackage{tikz}
\usepackage{orcidlink}

\usetikzlibrary{tikzmark,arrows.meta}

\makeatletter
\def\Huge{\@setfontsize{\Huge}{24}{28pt}}
\makeatother

\definecolor{impgreen}{RGB}{0,168,72}
\definecolor{itgray}{RGB}{163,163,163}

\begin{document}

\title{LoRa-MOS: Density-Decay-Robust LiDAR Moving Object Segmentation via Logarithmic Spatial Representation and Range-Balanced Learning}

\author{Minjae Lee\raisebox{0.5ex}{\orcidlink{0009-0005-2796-3207}}, Jiho Bae\raisebox{0.5ex}{\orcidlink{0009-0004-5942-4972}}, Jongmin Kim\raisebox{0.5ex}{\orcidlink{0009-0002-7152-4533}}, Gun-Woo Kim\raisebox{0.5ex}{\orcidlink{0000-0001-5643-4797}}, and Suwon Lee\raisebox{0.5ex}{\orcidlink{0000-0003-2603-1385}}
        \thanks{Manuscript received: April 18, 2026; Revised: July 25, 2026; Accepted: September 22, 2026.}
        \thanks{This paper was recommended for publication by Editor Joerg Stueckler upon evaluation of the Associate Editor and Reviewers' comments.}
        \thanks{This work was partially supported by the Regional Innovation System Education (RISE) program through the RISE Center, Gyeongsangnam-do, funded by the Ministry of Education (MOE) and the Gyeongsangnam-do Provincial Government, Republic of Korea (2026-RISE-16-001) and the Learning Academic research institution for Master's\textperiodcentered{}PhD students, and Postdocs (LAMP) Program of the National Research Foundation of Korea (NRF) grant funded by the MOE (RS-2023-00301974). (\emph{Corresponding authors: Gun-Woo Kim; Suwon Lee.})}
        \thanks{The authors are with the Department of Computer Science and Engineering, Gyeongsang National University, Jinju-si 52828, South Korea (e-mail: \mbox{wjdchs0129@gnu.ac.kr}; \mbox{dream\_cacao\_jh@naver.com}; \mbox{jongmin1201@gnu.ac.kr}; \mbox{gunwoo.kim@gnu.ac.kr}; \mbox{leesuwon@gnu.ac.kr}).}
        \thanks{Codes are available at https://github.com/MinChoi0129/LoRaMOS.}
        \thanks{\copyright~2026 The Authors. This work is licensed under a Creative Commons Attribution 4.0 License. For more information, see https://creativecommons.org/licenses/by/4.0/.}
        \thanks{Digital Object Identifier (DOI): 10.1109/LRA.2026.3742273.}}

\markboth{IEEE ROBOTICS AND AUTOMATION LETTERS. PREPRINT VERSION. ACCEPTED SEPTEMBER, 2026}%
{Lee \MakeLowercase{\textit{et al.}}: LoRa-MOS: Density-Decay-Robust LiDAR Moving Object Segmentation}

\maketitle

\begin{abstract}
    Moving object segmentation (MOS) is a fundamental component for safety in LiDAR-based autonomous driving.
    However, the performance of existing MOS frameworks drops sharply with distance, mainly due to the inverse-square decay of LiDAR point density and the near-field bias of standard training pipelines.
    Conventional bird's eye view (BEV) representations amplify this by allocating spatial resolution uniformly, leaving far-field regions severely under-represented.
    We propose LoRa-MOS, a far-field robust MOS framework that addresses these limitations through three complementary strategies.
    First, we introduce a logarithmic BEV projection that mitigates radial density decay by redistributing points to balance density across varying ranges for consistent feature extraction.
    Second, a range-balanced learning strategy prevents optimization from being dominated by dense near-field points.
    Third, we adopt a dual-branch semantic guidance scheme that couples a range-view movable predictor with a BEV moving predictor to exploit their complementary strengths.
    Extensive distance-stratified experiments show that LoRa-MOS achieves substantial far-field gains while maintaining competitive near-field IoU and real-time inference speed.
\end{abstract}


\section{Introduction}
\label{sec:introduction}

\IEEEPARstart{I}{n} light detection and ranging (LiDAR) based autonomous driving, moving object segmentation (MOS) distinguishes moving objects from stationary backgrounds.
By identifying dynamic elements in a scene, MOS improves the reliability of downstream tasks such as 3D map cleaning \cite{mapclean}, path planning \cite{pathplanning}, and proactive collision avoidance \cite{collisionavoid}.
Early MOS research centered on 2D projection, such as range view (RV) methods including LMNet \cite{lmnet}, RVMOS \cite{rvmos}, and MF-MOS \cite{mfmos}, which prioritize computational efficiency and real-time processing.
To preserve 3D geometric detail, nonprojection-based methods such as 4DMOS \cite{4dmos} and InsMOS \cite{insmos} directly process raw 3D point clouds or sparse volumes.
Recently, the trend has shifted toward multiview architectures such as StreamMOS \cite{streammos} and SwiftMOS \cite{swiftmos}, which combine complementary spatial features of bird's eye view (BEV) and RV with semantic hints to improve segmentation performance.

\begin{figure}[t]
    \centering
    \includegraphics[width=\linewidth]{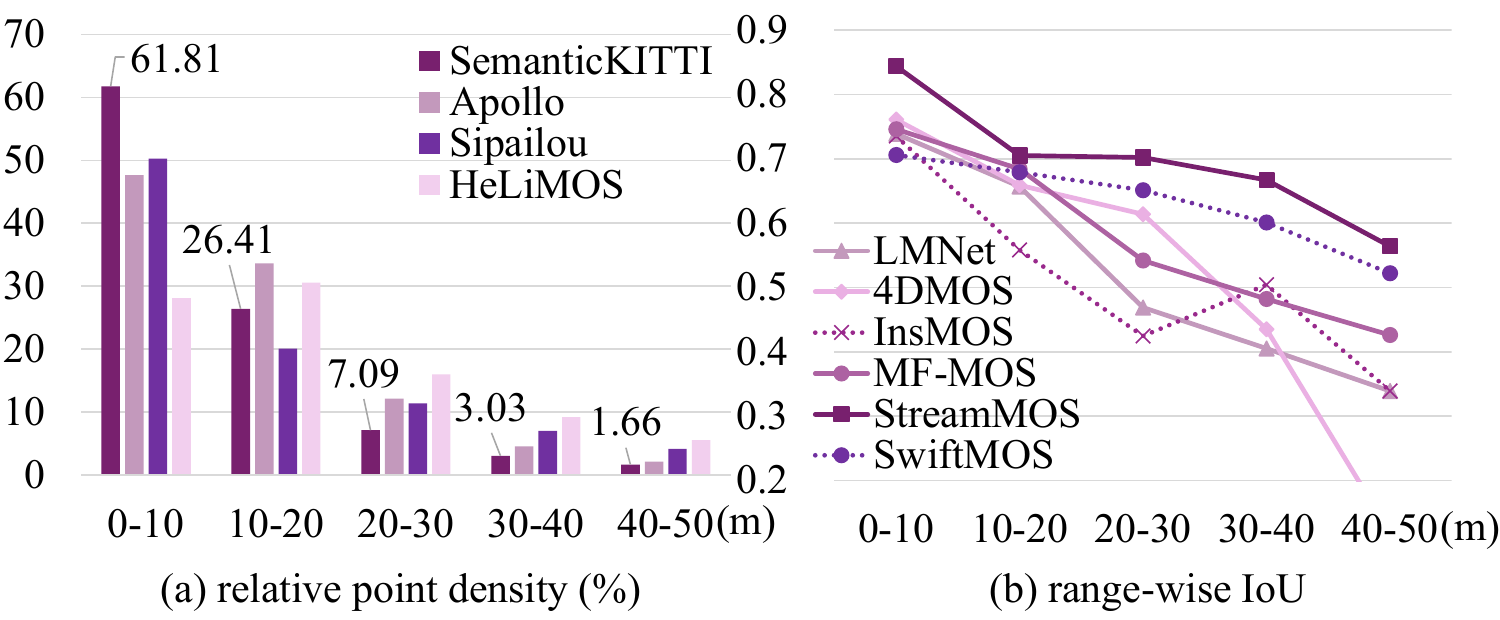}
    \caption{Range-wise analysis of point density and model performance.
        (a) Relative point density across distance ranges for SemanticKITTI, Apollo, Sipailou Campus, and HeLiMOS.
        (b) Range-wise IoU analysis for various MOS models, showing degradation as distance increases.}
    \label{fig:density_and_problem_definition}
\end{figure}

A major challenge in LiDAR perception stems from a fundamental physical property of the sensor: point density is high at close range and decreases rapidly as distance increases, often following an inverse-square relationship.
Fig.~\ref{fig:density_and_problem_definition}(a) illustrates this sharp density drop across several major datasets, such as SemanticKITTI \cite{semantickitti}, Sipailou Campus \cite{motionbev}, Apollo \cite{l3net}, and HeLiMOS \cite{helimos}.

This confirms that point density declines for all sensor types as range increases, so laser resolution becomes coarser and a distant object is represented by far fewer points.
Beyond 40 meters, the points returned from a single object can drop significantly, making it difficult for networks to extract reliable geometric features or identify consistent motion patterns.

\IEEEpubidadjcol

Most MOS frameworks are evaluated using intersection over union (IoU), defined as:
\begin{equation}
    \mathrm{IoU} = \frac{\mathrm{TP}}{\mathrm{TP} + \mathrm{FP} + \mathrm{FN}},
\end{equation}
as the primary metric, where the positive label represents an object's moving state.
However, as shown in Fig.~\ref{fig:density_and_problem_definition}(b), IoU drops sharply as distance increases.
This loss stems not only from hardware limitations but also from a training bias common in deep learning models.
Because most point clouds concentrate in the near-field, models tend to focus on these high-density areas that are easy to classify and geometrically rich, which naturally inflates the global IoU score.

Consequently, the network prioritizes dense near-sensor clusters to reach high overall IoU, neglecting far-field regions where motion prediction is inherently harder owing to sparse and unreliable returns.
Robust performance across all distances thus remains a key challenge for safety, because at high speed a far-field object becomes an immediate near-field hazard within moments.
To close this gap, we analyze the structural limits of current representations.

Early RV-based methods convert 3D data into 2D images but suffer two major flaws.
First, perspective distortion leaves distant objects with insufficient resolution to capture motion cues.
Second, many-to-one mapping collapses multiple points into a single pixel, discarding far-field details and forcing the network toward the information-rich near-field.
To handle 3D data directly, nonprojection models often use engines such as MinkowskiEngine \cite{Minkowski} for voxel-based processing.
Sparse convolution processes 3D volumes efficiently, yet uniform voxelization still struggles to capture distant objects, since assigning the same resolution to near and far regions ignores the natural point sparsity at long ranges.

Multiview research combines the benefits of BEV and RV.
BEV captures horizontal motion through ghosting effects, where an object leaves displaced trails across accumulated frames, but loses height information and becomes extremely sparse at the grid edges.
In contrast, RV represents lateral movement well but lacks consistent cues for depth-wise motion, where objects only appear to change in size.
Crucially, even advanced frameworks such as StreamMOS still rely on standard linear BEV grids, using deformable attention \cite{deformattn} for far-field feature aggregation, which struggles to resolve the rapid loss of spatial information at long ranges.
We analyze these representation limits and propose LoRa-MOS, a framework for distance-robust performance through a nonlinear spatial representation and a range-balanced learning strategy.
The main contributions of this study are as follows:
\begin{itemize}
    \item \emph{Distance-Wise Evaluation:} We conduct distance-stratified experiments that reveal degradation hidden by global IoU, and report IDW-IoU, an inverse-density-weighted metric that summarizes far-field robustness in a single value.
    \item \emph{Logarithmic BEV Projection (LogBEV):} We introduce a nonlinear spatial representation that logarithmically warps the BEV grid, considering sparse distant regions to balance per-cell point density across ranges and preserve far-field motion features.
    \item \emph{Range-Balanced Learning (RBL):} We introduce a training scheme that prevents model bias toward dense near-field points, ensuring balanced optimization across all ranges through a range-aware random sampler.
\end{itemize}

\section{Related Work}
\label{sec:related_work}

\subsection{LiDAR Point Cloud Sparsity at Long Range}
\label{subsec:lidar_sparsity}

LiDAR sensors inherently suffer range-dependent density degradation.
To mitigate this, several studies have focused on optimizing data at the input stage.
LiUpNet \cite{liupnet} proposed an upsampling strategy using a transformer-based feature extractor to reconstruct high-resolution point clouds.
However, this approach faces challenges in real-time processing because the upsampling process incurs high computational costs.
It is also vulnerable to geometric distortions in regions where the initial information is too sparse.
Alternatively, Corral-Soto et al. \cite{rpdo} introduced a preprocessing mechanism that adjusts sampling ratios across different range intervals.
This technique uses range-stratified input sampling, which is conceptually similar to our approach.
However, the Markov Chain Monte Carlo (MCMC) optimization proposed in their study to identify optimal parameters is too slow for practical, real-time applications.

\subsection{Spatial Representations for LiDAR Perception}
\label{subsec:spatial_representations}

Spatial representation is critical for managing point cloud sparsity and nonuniformity.
Existing methods can be grouped into projection-based, volumetric, and non-Cartesian coordinate systems.

\indent\emph{Projection-based Methods:}
These methods transform 3D data into 2D grids.
RV methods maximize computational efficiency and produce dense images.
However, they introduce perspective distortions that compress distant information into a few pixels.
While MF-MOS improves performance by exploiting range image characteristics, RV approaches remain vulnerable to errors at object boundaries.
For instance, misclassifying static points near a moving object causes shadow artifacts, where the empty region behind it is wrongly identified as moving.
In contrast, BEV projections based on Cartesian coordinates offer an intuitive top-down view.
However, they ignore the radial density of LiDAR sensors.
The center remains dense, but the representation grows increasingly sparse with distance from the sensor.
Notably, SwiftMOS and StreamMOS use a multiview architecture incorporating both RV and BEV.
However, their BEV branch uses a standard Cartesian projection, limiting their ability to handle long-range sparsity.

\indent\emph{Volumetric and Pseudo-3D Methods:}
Voxel-based methods allocate fixed spatial resolution regardless of distance, ignoring the physical nature of LiDAR data.
PointPillars \cite{pointpillars} used a pseudo-3D representation by encoding points into vertical pillars.
This approach balances efficiency and performance but encounters range-dependent density imbalances.

\indent\emph{Non-Cartesian Systems:}
PolarNet \cite{polarnet} and Cylinder3D \cite{cylinder3d} manage point sparsity in large-scale environments by redistributing points into polar or cylindrical shapes.
While these methods rearrange data geometrically, they only partially mitigate the inverse-square density decay ($1/r^2$).
Because a polar grid cell's area scales linearly with distance ($\propto r$), the resulting density still suffers a $1/r$ decline.
They do not explicitly target the same radial density-balancing objective.
This gap motivates our LogBEV representation, which applies a logarithmic radial warp that substantially reduces the radial density decay of the point cloud.

\begin{figure*}[t]
    \centering
    \includegraphics[width=\linewidth]{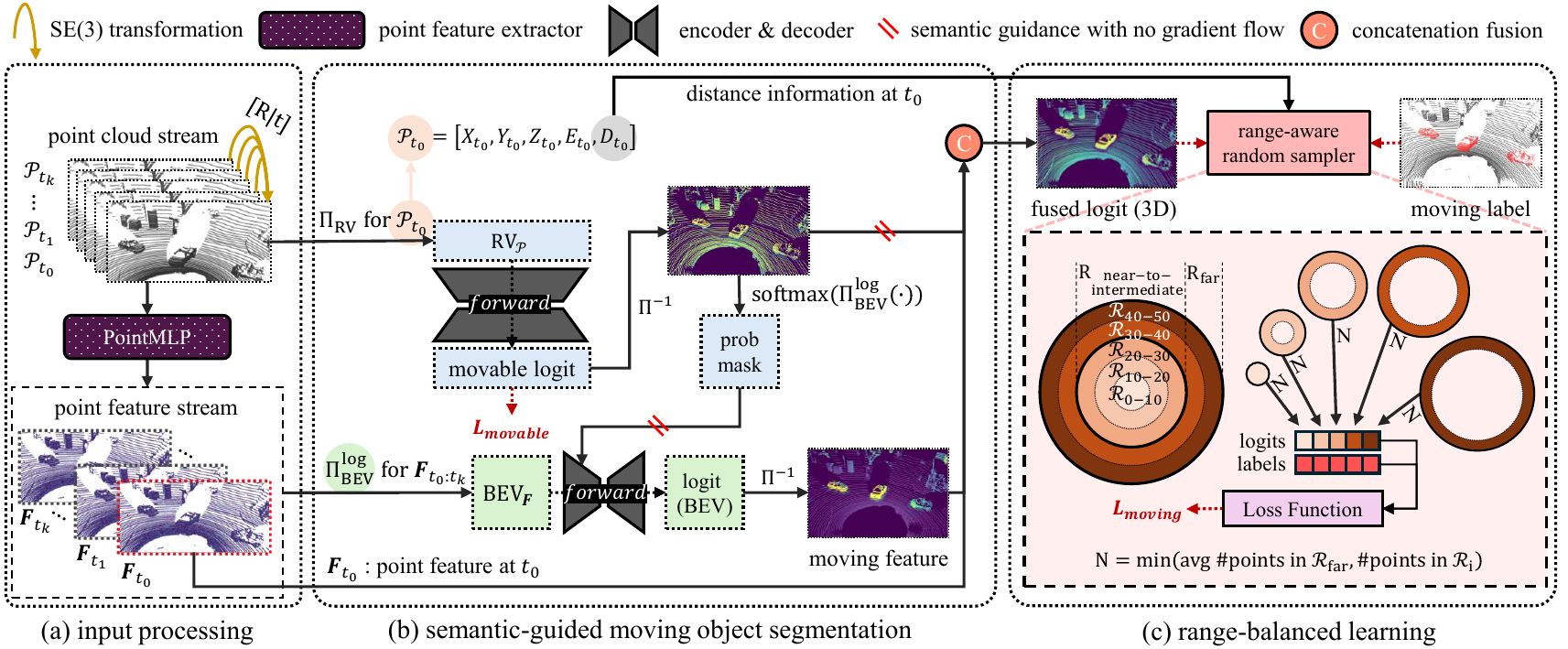}
    \caption{Overall pipeline of the proposed MOS technique.
        (a) Sequential input processing and feature extraction.
        (b) Semantic-guided fusion of RV and logarithmic BEV streams.
        (c) Range-balanced learning employing a range-aware random sampler to balance point contributions across ranges.}
    \label{fig:architecture}
\end{figure*}

\subsection{Imbalance-Aware Learning Strategies}
\label{subsec:imbalance_learning}

Standard learning strategies for imbalance usually focus on class distribution or the learning difficulty of individual samples.
For example, Cui et al. \cite{cbloss} re-weight the loss of each class by the inverse of its effective number of samples, while OHEM \cite{ohem} selects hard examples with high loss for backpropagation.
Lee and Kim \cite{resolvinglee} adjust the loss function based on how often a class appears.
However, these strategies focus on label distributions and ignore the spatial characteristics of the LiDAR sensor itself.
Because points are heavily concentrated at close range, models naturally prioritize high-density areas and often overlook sparse points in the far-field.

PCB-RandNet \cite{polarsample} preserves mid- to long-range points effectively and improved various baseline models through balanced random sampling within polar cylindrical blocks.
However, this method requires additional computation for coordinate transformation and relies on fine-grained hyperparameters such as spatial resolution.
Thus a simpler and more efficient approach is called for to address these challenges.
Rather than modifying the loss function, the proposed approach uses the radial distance alone to select which points reach the loss function to balance their contributions across the depth of the range.

\section{Methodology}
\label{sec:methodologies}

\subsection{Input Processing with Nonlinear Projections}
\label{subsec:input_processing}

The framework processes a sequence of $k+1$ accumulated LiDAR frames $\mathcal{P} = [X, Y, Z, E, D]$, where $X, Y, Z$ are 3D coordinates, $E$ is the emission intensity, and $D$ is the radial distance.
With $t_0$ as the current time step, frames from $t_1$ to $t_k$ are aligned to the $t_0$ coordinate system using $\mathrm{SE}(3)$ transformation matrices $[\mathrm{R}|\mathrm{t}]$, where $\mathrm{R}$ is the rotation matrix and $\mathrm{t}$ is the translation vector.
To simulate real-world sensor noise, vibrations, and pose inaccuracies inherent in simultaneous localization and mapping (SLAM) \cite{sumapp}, we apply point-wise Gaussian augmentation ($\mu=0, \sigma=0.01$) and perform X- and Y-axis flipping.

The RV network functions as a semantic guide at $t_0$ and uses only $\mathcal{P}_{t_0}$ via the projection method ($\Pi_{\mathrm{RV}}$) established in LMNet.
In contrast, the BEV network captures temporal motion cues by extracting point-wise features from all $k+1$ frames using a PointNet-style MLP \cite{pointnet}, depicted in the purple rectangle in Fig.~\ref{fig:architecture}(a).
All features are then projected using our LogBEV operator ($\Pi_{\mathrm{BEV}}^{\log}$), which warps the spatial grid through a logarithmic mapping.
Standard Cartesian projections often cause near-field saturation and far-field sparsity, hindering convolutional kernels from extracting consistent features.
LogBEV addresses this by making point densities across different ranges more similar to assist in effective feature extraction.

Let the horizontal and vertical intervals of the LiDAR at distance $r$ be $(r\Delta\phi)$ and $(r\Delta\theta)$, and define a sensor-specific constant $L = 1/(\Delta\phi \Delta\theta)$.
The inherent point density from the sensor is defined as:
\begin{equation}
    \frac{(\frac{1}{\Delta\phi \Delta\theta}) \cdot d\phi \cdot d\theta}{(r d\phi)(r d\theta)} = \frac{L}{r^2}. \label{eq:lidar_density}
\end{equation}
We therefore require each warped cell to attain a target density $K$, where $dN_{\mathrm{BEV}}$ denotes the number of points in a warped cell of area $r'\,dr'\,d\phi$ as given below.
\begin{equation}
    dN_{\mathrm{BEV}} = K\,r'\,dr'\,d\phi. \label{eq:target_density}
\end{equation}
Given that the warp only relocates points, $dN_{\mathrm{BEV}}$ is identical to the count of the source ring of area $r\,dr\,d\phi$, which follows from the sensor density in Eq.~\ref{eq:lidar_density}.
Equating the two expressions for $dN_{\mathrm{BEV}}$ and absorbing $L$ and $K$ into the proportionality yields the design relation
\begin{equation}
    \int \frac{1}{r}\,dr \;\propto\; \int r'\,dr'. \label{eq:integral_relation}
\end{equation}

\begin{figure}[t]
    \centering
    \includegraphics[width=\linewidth]{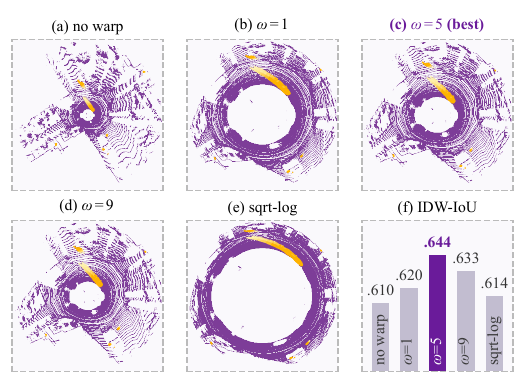}
    \caption{LogBEV warping, with moving points shown in yellow.
        As the warp redistributes the grid (no warp, several $\omega$, and the exact sqrt-log map), the saturated near-field and the sparse far-field are projected more evenly, and (f) reports the IDW-IoU of each setting.}
    \label{fig:warp_factor}
\end{figure}

Solving Eq.~\ref{eq:integral_relation} theoretically yields the square-root logarithmic (sqrt-log) map $r' = \sqrt{P \ln r + Q}$.
However, enforcing this exact uniformity is not essential in practice because the sqrt-log map over-compresses the grid and opens a large empty core at the BEV center (see Fig.~\ref{fig:warp_factor}(e)) with the most severe near-field emptying on almost every sensor as shown in Table~\ref{table:density_flattening}.
This dependence should be loosened for a general-purpose warp because it also depends on the sensor-specific constant $L$.
The square root is also unstable near the origin where its derivative diverges.
We therefore retain only the logarithmic form rather than the square root and smooth the deviations from this relaxation with a single hyperparameter $\omega$:
\begin{equation}
    r^{\prime} = \omega\ln(1 + \frac{1}{\omega} r). \label{eq:log_warping}
\end{equation}

The logarithm alone spreads the far-field sufficiently to ease the density gradient.
The factor $\omega$ holds the map gradient near one at the origin, preserving the Cartesian scale close to the sensor.
Since $\omega$ shares the unit of length with $r$, the logarithm argument in Eq.~\ref{eq:log_warping} is dimensionless and $r'$ keeps a length scale.
It also sets the warp strength, as larger $\omega$ keeps the grid closer to the original BEV while smaller $\omega$ sharpens the near-center compression.
As $\omega$ approaches zero, the density becomes flat while the geometric structure is lost because the map collapses almost all points onto a thin ring.
An appropriate $\omega$ therefore retains sufficient near-field detail while still lowering the coefficient of variation (CoV) of per-cell density.
With this setting, the warp lowers this variation consistently from spinning to solid-state sensors, for example from $1.01$ to $0.41$ on KITTI (Table~\ref{table:density_flattening}).
Warping results for several $\omega$ appear in Fig.~\ref{fig:warp_factor}(b)-(d).

\subsection{Semantic-Guided Moving Object Segmentation}
\label{subsec:semantic_guided_mos}

As illustrated in Fig.~\ref{fig:architecture}(b), the projected inputs pass through the RV and BEV networks to generate movable and moving predictions, respectively.
The RV-based movable probability map $m$ is transformed into the BEV domain via a view transformation to provide auxiliary guidance for the BEV encoder and subsequent 3D fusion process.
This mechanism helps the network focus on motion-critical regions by refining the spatial representation.
The pixel-wise feature amplification modulates the encoder feature map $e$ by the movable map $m$ through a residual attention \cite{resiattn1} structure as $\hat{e} = e \otimes (1 + m)$, with $\otimes$ the element-wise multiplication.
We adopt this dual-stream design because the RV domain converges on spatial semantics (movable), while the BEV stream specializes in temporal dynamics (moving).
To preserve their distinct functionalities, we explicitly disable gradient flow during the guidance process.
This stop-gradient operation helps the two branches converge stably.

\begin{table}[t]
    \centering
    \caption{Density flattening across five LiDAR sensors, as the coefficient of variation (CoV) of points per cell and near-field empty-cell ratio under the Cartesian (Cart.), square-root logarithmic (sqrt-log), and LogBEV maps.}
    \label{table:density_flattening}
    \resizebox{\linewidth}{!}{
        \begin{tabular}{lcccccc}
            \toprule
            \textbf{Sensor}               & \multicolumn{3}{c}{\textbf{CoV (pts/cell)}\,$\downarrow$} & \multicolumn{3}{c}{\textbf{Empty 0-10m (\%)}}                                                                          \\
            \cmidrule(lr){2-4}\cmidrule(lr){5-7}
            \textbf{}                     & \textbf{Cart.}                                            & \textbf{sqrt-log}                                           & \textbf{LogBEV} & \textbf{Cart.} & \textbf{sqrt-log} & \textbf{LogBEV} \\
            \midrule
            KITTI (spinning)              & 1.01                                                      & 0.10                                                        & 0.41            & 45             & 81                & 66              \\
            Apollo (spinning)             & 0.73                                                      & 0.09                                                        & 0.20            & 38             & 78                & 63              \\
            HeLiMOS [Ouster] (spinning)   & 0.99                                                      & 0.18                                                        & 0.37            & 84             & 96                & 91              \\
            HeLiMOS [Livox] (solid-state) & 0.57                                                      & 0.23                                                        & 0.10            & 87             & 97                & 93              \\
            HeLiMOS [Aeva] (solid-state)  & 0.64                                                      & 0.15                                                        & 0.15            & 97             & 99                & 99              \\
            \bottomrule
        \end{tabular}
    }
\end{table}

\subsection{Range-Balanced Learning}
\label{subsec:range_balanced_learning}

To suppress the near-field bias caused by inherent LiDAR density variations, we design a range-aware random sampler (pink box in Fig.~\ref{fig:architecture}(c)) that performs RBL (mentioned in Section~\ref{sec:introduction}).
We partition the space into the radial zones $\mathcal{R}$ (see Section~\ref{subsec:experimental_setup}).
In this work, the far-field is defined as the two outermost zones $\mathcal{R}_{\mathrm{far}}=\{(30,40),(40,50)\}$, and this 30-50m criterion is used consistently throughout our evaluation.
Let $n_i$ denote the number of points that fall in zone $i$ ($\mathcal{R}_i$).
The target sample size $b$ is then set to the mean point count over the far-field zones as:
\begin{equation}
    b = \frac{1}{|\mathcal{R}_{\mathrm{far}}|} \sum_{i \in \mathcal{R}_{\mathrm{far}}} n_i. \label{eq:rbl_budget}
\end{equation}
At each training step, the range-aware random sampler randomly keeps $\min(n_i, b)$ points from every zone, and the loss is computed on the pooled samples.
All of the range zones contribute similarly to the gradient because dense near-field zones are limited to $b$ points while sparse zones keep all of theirs.

RBL therefore forms the set of prediction-target pairs delivered to the loss function rather than modifying the loss function itself.
This sampling-level design distinguishes RBL from inverse-density weighting, focal loss, and hard-example mining, which reweight all of the points that are retained.
Although regulating near-field density per iteration might seem to reduce spatial detail, the sampler's stochastic nature resolves this.
By selecting different high-density subsets in each training step, the model cumulatively captures the full spatial distribution, preventing bias toward specific dense clusters.
A detailed analysis of the effect of RBL is provided in Section~\ref{subsec:ablation_study}.
For the objective, we adopt the widely used weighted cross-entropy and Lov\'{a}sz-Softmax losses \cite{wce, lovasz} for each prediction mode as:
\begin{equation}
    \mathcal{L}_{total} = \sum_{m \in \{moving,\, movable\}} \big( \mathcal{L}_{WCE}^{m} + \mathcal{L}_{Lov\acute{a}sz}^{m} \big). \label{eq:total_loss}
\end{equation}

Ultimately, this framework preserves geometric details while delivering a more range-balanced optimization signal.

\section{Experiments}
\label{sec:experiments}

\subsection{Experimental Setup}
\label{subsec:experimental_setup}

\indent\emph{Datasets:}
We used SemanticKITTI as the primary benchmark to validate the performance of LoRa-MOS.
We performed cross-dataset generalization experiments on the Apollo dataset, which features a fundamentally different environmental distribution.
This was intended not only to demonstrate model generalizability but also to verify that the proposed LogBEV and RBL are not merely overfitted to the specific characteristics of SemanticKITTI.

\begin{table*}[t]
    \centering
    \caption{Comparison with state-of-the-art MOS methods on SemanticKITTI.
        Moving IoU is reported for the five distance intervals from 0-10m to 40-50m, together with the full IoU over all points and the IDW-IoU.
        Rows labeled w/ and set in gray italic are existing models augmented with our components.
        Bold marks the highest IoU among the published models without our components.}
    \label{table:sota_comparison}
    \resizebox{\linewidth}{!}{
        \begin{tabular*}{\textwidth}{@{\extracolsep{\fill}}lcccccccc}
            \toprule
            \textbf{Model} & \textbf{Year} & \textbf{0-10m} & \textbf{10-20m} & \textbf{20-30m} & \textbf{30-40m} & \textbf{40-50m} & \textbf{Full IoU} & \textbf{IDW-IoU} \\
            \midrule
            LMNet          & 2021 & 0.739 & 0.657 & 0.469 & 0.405 & 0.339 & 0.671 & 0.388 \\
            4DMOS & 2022 & 0.761 & \tikzmarknode{c12}{0.659} & \tikzmarknode{c23}{0.614} & \tikzmarknode{c34}{0.435} & \tikzmarknode{c45}{0.119} & 0.697 & \tikzmarknode{cidw}{0.291} \\
            4DMOS w/ \textbf{RBL} & -- & \textit{\textcolor{itgray}{0.709}} & \tikzmarknode{d12}{\textit{\textcolor{itgray}{0.677}}} & \tikzmarknode{d23}{\textit{\textcolor{itgray}{0.701}}} & \tikzmarknode{d34}{\textit{\textcolor{itgray}{0.616}}} & \tikzmarknode{d45}{\textit{\textcolor{itgray}{0.269}}} & \textit{\textcolor{itgray}{0.689}} & \tikzmarknode{didw}{\textit{\textcolor{itgray}{0.436}}} \\
            InsMOS         & 2023 & 0.735 & 0.558 & 0.424 & 0.504 & 0.339 & 0.630 & 0.408 \\
            MF-MOS         & 2024 & 0.746 & 0.684 & 0.542 & 0.482 & 0.426 & 0.697 & 0.468 \\
            StreamMOS & 2025 & \textbf{0.844} & 0.705 & \textbf{0.702} & \tikzmarknode{b30}{0.667} & \tikzmarknode{b40}{0.564} & \textbf{0.778} & \tikzmarknode{bidw}{0.617} \\
            StreamMOS w/ \textbf{LogBEV}+\textbf{RBL} & -- & \textit{\textcolor{itgray}{0.825}} & \textit{\textcolor{itgray}{0.692}} & \textit{\textcolor{itgray}{0.686}} & \tikzmarknode{a30}{\textit{\textcolor{itgray}{0.686}}} & \tikzmarknode{a40}{\textit{\textcolor{itgray}{0.612}}} & \textit{\textcolor{itgray}{0.764}} & \tikzmarknode{aidw}{\textit{\textcolor{itgray}{0.647}}} \\
            SwiftMOS       & 2026 & 0.706 & 0.679 & 0.651 & 0.601 & 0.522 & 0.688 & 0.567 \\
            \midrule
            LoRa-MOS (\textbf{Ours}) & -- & 0.755 & \textbf{0.754} & 0.681 & \textbf{0.674} & \textbf{0.613} & 0.745 & \textbf{0.644} \\
            \bottomrule
        \end{tabular*}
    }%
    \begin{tikzpicture}[overlay,remember picture,>={Stealth[length=3pt,width=2.4pt]}]
        \foreach \s/\t in {b30/a30,b40/a40,bidw/aidw,c12/d12,c23/d23,c34/d34,c45/d45,cidw/didw}
        \draw[impgreen,line width=0.5pt,->] ([xshift=1.6pt]\s.east)
        .. controls +(4.2pt,-2.4pt) and +(4.2pt,2.4pt) .. ([xshift=1.6pt]\t.east);
    \end{tikzpicture}%
\end{table*}

\begin{table*}[t]
    \centering
    \caption{Cross-dataset comparison on the Apollo dataset.
        All models are trained only on SemanticKITTI and evaluated on Apollo without fine-tuning.
        The metrics and the notation follow Table~\ref{table:sota_comparison}, including the gray italic w/ rows and the bold marking.}
    \label{table:apollo_comparison}
    \resizebox{\linewidth}{!}{
        \begin{tabular*}{\textwidth}{@{\extracolsep{\fill}}lcccccccc}
            \toprule
            \textbf{Model}     & \textbf{View Type} & \textbf{0-10m}          & \textbf{10-20m}         & \textbf{20-30m}         & \textbf{30-40m}         & \textbf{40-50m}         & \textbf{Full IoU}       & \textbf{IDW-IoU} \\
            \midrule
            MF-MOS    & RV        & 0.227          & 0.248          & 0.089          & 0.005          & 0.001          & 0.209          & 0.025            \\
            4DMOS     & 3D Voxel  & \tikzmarknode{p1}{0.669} & \tikzmarknode{p2}{0.705} & \tikzmarknode{p3}{0.654} & \tikzmarknode{p4}{0.424} & \tikzmarknode{p5}{0.149} & \tikzmarknode{pf}{0.662} & \tikzmarknode{pidw}{0.304} \\
            4DMOS w/ \textbf{RBL} & 3D Voxel  & \tikzmarknode{r1}{\textit{\textcolor{itgray}{0.747}}} & \tikzmarknode{r2}{\textit{\textcolor{itgray}{0.713}}} & \tikzmarknode{r3}{\textit{\textcolor{itgray}{0.696}}} & \tikzmarknode{r4}{\textit{\textcolor{itgray}{0.567}}} & \tikzmarknode{r5}{\textit{\textcolor{itgray}{0.222}}} & \tikzmarknode{rf}{\textit{\textcolor{itgray}{0.721}}} & \tikzmarknode{ridw}{\textit{\textcolor{itgray}{0.390}}} \\
            StreamMOS & BEV+RV    & 0.655          & 0.250          & 0.047          & 0.025          & 0.019          & 0.177          & 0.047            \\
            SwiftMOS  & BEV+RV    & 0.491          & 0.724          & \textbf{0.731} & \textbf{0.655} & 0.499          & 0.554          & 0.571            \\
            \midrule
            LoRa-MOS (\textbf{Ours})    & BEV+RV    & \textbf{0.711} &\textbf{0.741} & 0.721          & 0.654          &  \textbf{0.572} &  \textbf{0.714} &  \textbf{0.618}                 \\
            \bottomrule
        \end{tabular*}
    }%
    \begin{tikzpicture}[overlay,remember picture,>={Stealth[length=3pt,width=2.4pt]}]
        \foreach \s/\t in {p1/r1,p2/r2,p3/r3,p4/r4,p5/r5,pf/rf,pidw/ridw}
        \draw[impgreen,line width=0.5pt,->] ([xshift=1.6pt]\s.east)
        .. controls +(4.2pt,-2.4pt) and +(4.2pt,2.4pt) .. ([xshift=1.6pt]\t.east);
    \end{tikzpicture}%
\end{table*}

\begin{table}[t]
    \centering
    \caption{Inference speed for CPU preprocessing and GPU forward.}
    \label{table:inference_speed_hz}
    \resizebox{\columnwidth}{!}{
        \begin{tabular}{lcccc}
            \toprule
            \textbf{Model}      & \textbf{Dim.} & \makecell{\textbf{Preprocessing}                           \\\textbf{(ms)}} & \makecell{\textbf{GPU Forward}\\\textbf{(ms)}} & \makecell{\textbf{Throughput}\\\textbf{(Hz)}} \\
            \midrule
            LMNet               & 2D            & 107.9 $\pm$ 3.7                  & 12.53 $\pm$ 0.03 & 8.3  \\
            InsMOS              & 3D            & 72.9 $\pm$ 2.0                   & 46.89 $\pm$ 14.60 & 8.3  \\
            SwiftMOS            & 2D+2D         & 28.6 $\pm$ 0.8                   & 14.48 $\pm$ 0.29 & 23.2 \\
            StreamMOS           & 2D+2D         & 3.3 $\pm$ 0.1                    & 48.88 $\pm$ 1.22 & 19.2 \\
            StreamMOS w/ LogBEV & 2D+2D         & 7.3 $\pm$ 0.3                    & 48.88 $\pm$ 1.22 & 17.8 \\
            \midrule
            LoRa-MOS w/o LogBEV & 2D+2D         & 17.9 $\pm$ 0.6                   & 29.90 $\pm$ 0.08 & 20.9 \\
            LoRa-MOS            & 2D+2D         & 36.5 $\pm$ 0.3                   & 29.90 $\pm$ 0.08 & 15.1 \\
            \bottomrule
        \end{tabular}
    }
\end{table}

\begin{figure}[t]
    \centering
    \includegraphics[width=\linewidth]{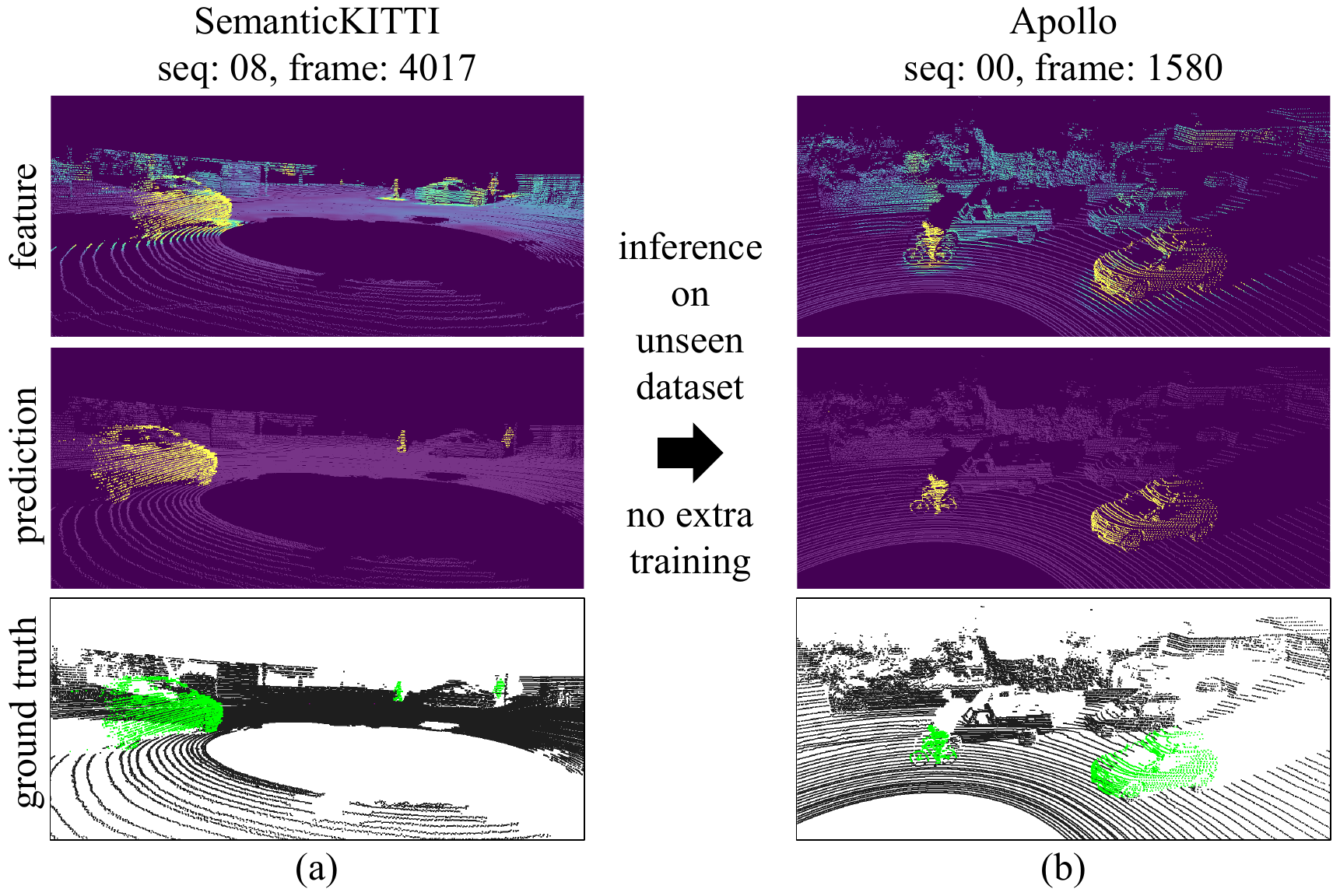}
    \caption{Generalization performance on unseen datasets.
        Comparison of feature extraction, prediction, and ground truth between (a) SemanticKITTI and (b) Apollo sequences using a model trained only on SemanticKITTI.}
    \label{fig:generalization_qual_comparison}
\end{figure}

\indent\emph{Evaluation Metric:}
The definition of IoU for MOS follows the formulation as mentioned in Section~\ref{sec:introduction}.
To thoroughly assess distance-dependent robustness, we report IoU at each distance interval $i \in \mathcal{R}$, where the set of distance intervals (unit: m) $\mathcal{R}$ is defined as:
$$\mathcal{R} = \{ (0, 10), (10, 20), (20, 30), (30, 40), (40, 50) \}.$$
Per-interval IoU shows how performance varies with distance but does not provide a single summary value, whereas the Full IoU is dominated by the dense near-field and hides far-range behavior.
We therefore additionally report an inverse-density-weighted IoU (IDW-IoU), defined as:
\[ \text{IDW-IoU} = \sum_{i \in \mathcal{R}} \bar{w}_i \, \text{IoU}_i, \quad \bar{w}_i = \operatorname*{mean}_{s} \left( \frac{1/n_i^{s}}{\textstyle\sum_{j \in \mathcal{R}} 1/n_j^{s}} \right),  \]
where $n_i^{s}$ is the number of points observed in interval $i$ of scan $s$ and $\bar{w}_i$ thus averages the normalized inverse point count over all evaluation scans.
IDW-IoU emphasizes sparsely sampled ranges by weighting each range by its inverse point density.

In addition to these accuracy metrics, we measured inference speed by computing the mean and standard deviation over 1,000 independent inference trials for each model to ensure statistical reliability.
To obtain precise latency measurements, device-level synchronization was strictly enforced to eliminate timing discrepancies caused by asynchronous GPU executions.

\indent\emph{Environment:}
Our proposed LoRa-MOS models were trained on a system equipped with a single NVIDIA RTX 5090 GPU.
However, to guarantee a fair comparison across all legacy baseline models, the performance evaluation and inference latency measurements were conducted in a unified environment featuring a single NVIDIA RTX 4090 GPU.

\subsection{Implementation Details}
\label{subsec:implementation_details}

For training, we set the batch size to 4.
The warping coefficient $\omega$ was set to 5.0, determined through experiments in Section~\ref{subsec:hyperparameter_warping}.
Following prior studies, we accumulated 8 frames, the current frame and $k=7$ past frames, as input.
We used the SGD optimizer with a momentum of 0.9, weight decay of 0.001, and Nesterov accelerated gradient.
We set the initial learning rate to 0.02 and applied a step-based scheduler that reduced it by a factor of 0.5 every 10 epochs over 100 epochs to ensure convergence.

\begin{table*}[t]
    \centering
    \caption{Component ablation of LoRa-MOS over the moving and movable branch views, logarithmic BEV warping (LogBEV), and range-balanced learning (RBL).
        Cases (a) to (j) vary which components are active, and case (k) is our full model, which performs best across most ranges and metrics.}
    \label{table:ablation_study}
    \resizebox{\linewidth}{!}{
        \begin{tabular*}{\textwidth}{@{\extracolsep{\fill}}cccccccccccc}
            \toprule
            \textbf{Case} & \textbf{Moving} & \textbf{Movable} & \textbf{LogBEV} & \textbf{RBL} & \textbf{0-10m} & \textbf{10-20m} & \textbf{20-30m} & \textbf{30-40m} & \textbf{40-50m} & \textbf{Full IoU} & \textbf{IDW-IoU} \\
            \midrule
            (a) & BEV & & & & 0.655 & 0.642 & 0.612 & 0.576 & 0.504 & 0.643 & 0.543 \\
            (b) & RV  & & & & 0.641 & 0.598 & 0.515 & 0.482 & 0.466 & 0.609 & 0.483 \\
            (c) & BEV & $\checkmark$(RV)  & & & 0.691 & 0.684 & 0.634 & 0.616 & 0.522 & 0.680 & 0.569 \\
            (d) & BEV & $\checkmark$(BEV) & & & 0.712 & 0.665 & 0.594 & 0.549 & 0.557 & 0.681 & 0.565 \\
            (e) & BEV & & $\checkmark$ & & 0.786 & 0.693 & 0.630 & 0.619 & 0.512 & 0.736 & 0.565 \\
            (f) & BEV & & & $\checkmark$ & 0.632 & 0.634 & 0.652 & 0.640 & 0.558 & 0.633 & 0.595 \\
            (g) & BEV & $\checkmark$(RV)  & $\checkmark$ & & \textbf{0.793} & 0.714 & 0.592 & 0.585 & 0.493 & 0.741 & 0.542 \\
            (h) & BEV & $\checkmark$(RV)  & & $\checkmark$ & 0.733 & 0.709 & 0.664 & 0.633 & 0.578 & 0.715 & 0.610 \\
            (i) & BEV & & $\checkmark$ & $\checkmark$ & 0.712 & 0.717 & 0.669 & 0.670 & 0.582 & 0.708 & 0.623 \\
            (j) & RV & $\checkmark$(BEV) & $\checkmark$ & $\checkmark$ & 0.646 & 0.557 & 0.470 & 0.443 & 0.467 & 0.598 & 0.466 \\
            \midrule
            (k) & BEV & $\checkmark$(RV)  & $\checkmark$ & $\checkmark$ & 0.755 & \textbf{0.754} & \textbf{0.681} & \textbf{0.674} & \textbf{0.613} & \textbf{0.745} & \textbf{0.644} \\
            \bottomrule
        \end{tabular*}
    }
\end{table*}

\begin{figure}[t]
    \centering
    \includegraphics[width=\linewidth]{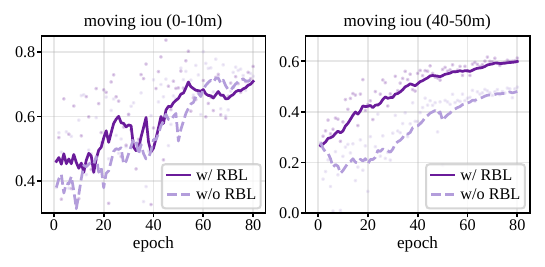}
    \caption{Convergence of the full model trained with RBL (case (k)) and without it (case (g)) in Table~\ref{table:ablation_study}.
        RBL increases the 40-50m margin at a small 0-10m cost.}
    \label{fig:rbl_convergence}
\end{figure}

\subsection{Performance Analysis}
\label{subsec:performance_analysis}

\indent\emph{Model-wise Comparison:}
As shown in Table~\ref{table:sota_comparison}, StreamMOS attains the highest Full IoU (0.778), driven largely by its IoU (0.844) in the dense 0-10m range.
LoRa-MOS yields a competitive Full IoU (0.745) and improves the 40-50m IoU by 4.9\%p over StreamMOS while recording the highest IDW-IoU (0.644) among all published standalone methods.

Integrating our components into StreamMOS further raises its IDW-IoU from 0.617 to 0.647, which shows that they are effective on a different backbone as well.
RBL alone lifts the voxel-based 4DMOS from 0.291 to 0.436 IDW-IoU, which indicates that it generalizes to non-projection-based methods.

\indent\emph{Performance on Unseen Datasets:}
We trained our model only on SemanticKITTI.
To show that our LogBEV warping and RBL strategy do not merely overfit a single dataset, we ran cross-dataset generalization experiments on Apollo, whose distribution differs fundamentally from SemanticKITTI.
To ensure that no model was penalized by mismatches in terms of format or scale, all models were evaluated under a common protocol with pose alignment and input normalization.
Even so, the representative RV, 3D, and BEV models in Table~\ref{table:apollo_comparison} behaved very differently under this domain shift.
LoRa-MOS outperforms SwiftMOS across all ranges except the 20-30m and 30-40m intervals, where the gaps stay within 1.0\%p and 0.1\%p.
4DMOS also remains nearly stable up to 30m, although its Full IoU falls 5.2\%p below LoRa-MOS.

In contrast, MF-MOS transfers poorly to Apollo.
Without input normalization its IoU drops to zero at every range, and even with normalization it reaches 0.227 only near the sensor before collapsing to near zero beyond 30m.
StreamMOS followed the same pattern, staying competitive at 0-10m (0.655) but falling to 0.047 by 20-30m and remaining near zero further out.
In both cases the transferred performance is confined to the dense near field, which is consistent with the near-field bias discussed in Section~\ref{sec:introduction}.
Overall, LoRa-MOS maintained stable performance despite the domain shift.
Fig.~\ref{fig:generalization_qual_comparison} qualitatively illustrates the model's representation power, visualizing 3D features, predictions, and ground truth for a SemanticKITTI validation sequence in (a) and an Apollo test sequence in (b).
Despite the different distributions, the model produced similar features for dynamic cars, static cars, roads, and walls, with predictions nearly identical to the ground truth.

\indent\emph{Real-Time Performance:}
Table~\ref{table:inference_speed_hz} separates inference into CPU preprocessing and GPU forward time.
LMNet and InsMOS were bottlenecked by heavy preprocessing (107.9ms and 72.9ms) that dominated their throughput and left both at 8.3Hz.
Our multiview LoRa-MOS ran in real time at 15.1Hz with a GPU forward pass (29.9ms) shorter than that of StreamMOS (48.88ms) given that LogBEV itself runs outside the network.
Its cost appears instead in preprocessing, where the warp defined in Eq.~\ref{eq:log_warping} is applied to every accumulated frame and therefore grows with the number of frames.

\begin{figure*}[t]
    \centering
    \includegraphics[width=0.92\linewidth]{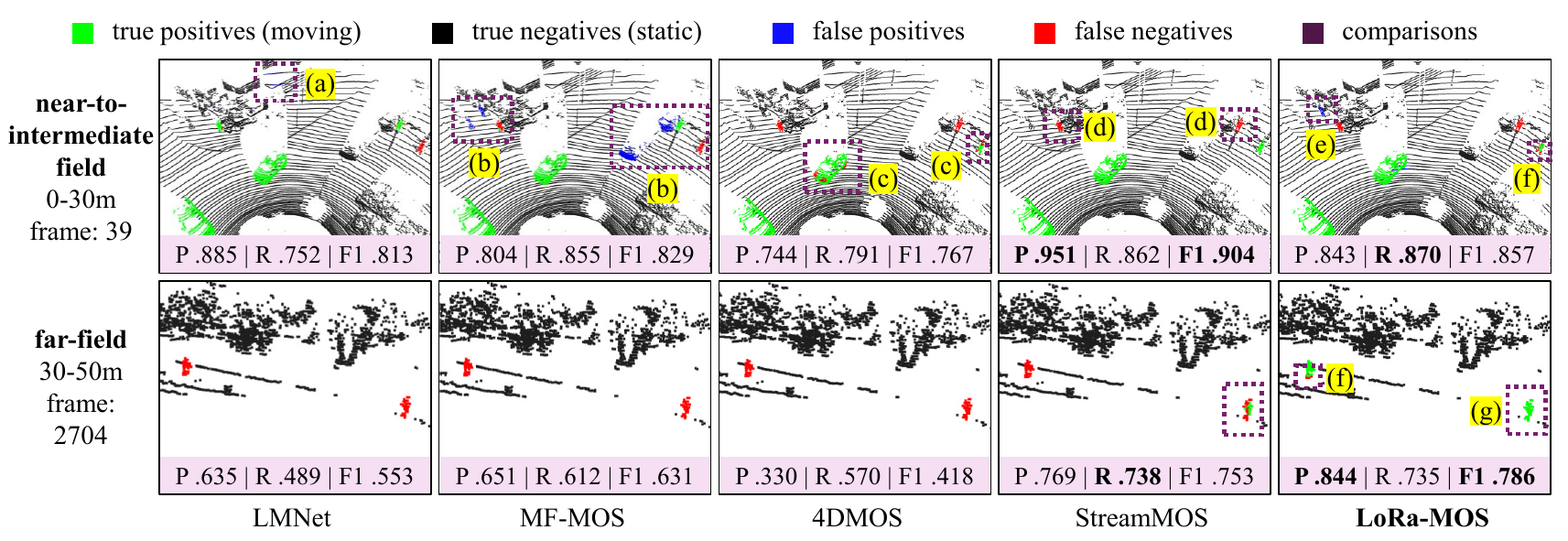}
    \caption{Qualitative comparison across ranges: (a) shadow artifacts in LMNet, (b) false positives on static structures in MF-MOS, (c) voxelization-induced failures in 4DMOS, (d) memory-propagated errors in StreamMOS, (e) occasional false positives in LoRa-MOS, (f) object-ground boundary ambiguity in all models, and (g) far-field dynamic segmentation only by LoRa-MOS. Per-model near/far precision, recall, and F1 are also reported.}
    \label{fig:qualitative}
\end{figure*}

\subsection{Ablation Study}
\label{subsec:ablation_study}

\indent\emph{Branch View Configuration:}
In Table~\ref{table:ablation_study}, case (a) and case (b) use a single view.
Case (a) with Cartesian BEV outperformed case (b) with RV on IDW-IoU (0.543 vs. 0.483) and on the Full IoU as well.
Thus, we adopted BEV for the moving branch as our baseline.
We guided a BEV moving branch with an RV movable branch because supplying the movable prior from RV in case (c) outperformed the BEV prior in case (d) on IDW-IoU (0.569 vs. 0.565) and mid-range performance.
The BEV branch retained object motion coherently across frames, whereas the RV branch offered dense appearance cues to separate movable from non-movable points.

\indent\emph{Effect of LogBEV:}
Case (e) added LogBEV to the baseline and lifted the Full IoU from 0.643 to 0.736, with IDW-IoU rising from 0.543 to 0.565.

As shown in Fig.~\ref{fig:warp_factor}(c), it redistributes density from saturated close and sparse far ranges, which narrowed the gap between them and thereby eased feature extraction for the convolutional kernels.
The gain was concentrated in the near and middle field, where the 0-10m IoU rose from 0.655 to 0.786 while the 40-50m IoU shifted only from 0.504 to 0.512.
A better representation alone therefore did not remove the near-field optimization bias, which is the role of RBL.

\indent\emph{Effect of RBL:}
Case (f) added RBL to the baseline and raised IDW-IoU from 0.543 to 0.595.
This gain increased with distance such that the 40-50m IoU improved from 0.504 to 0.558.
The same was true for the full model, in which case (k) and case (g) differed only in RBL.
As Fig.~\ref{fig:rbl_convergence} shows, RBL gained a clearly larger 40-50m margin over training at the cost of only a small 0-10m drop by equalizing each range instead of reweighting points.

\indent\emph{Component Synergy:}
Combining components in pairs improved the results further.
Adding LogBEV to the movable-guided model (case (g)) yielded the best 0-10m score (0.793) and a Full IoU of 0.741, although its IDW-IoU remained at 0.542, which revealed a near-field bias.
Replacing LogBEV with RBL (case (h)) increased the IDW-IoU to 0.610, and pairing LogBEV with RBL without guidance (case (i)) reached 0.623.

The full model in case (k) combined all components and performed the best in every interval beyond 10m, with the highest Full IoU (0.745) and IDW-IoU (0.644), accepting a slight 0-10m loss for the far-field gains.
Reversing the branches in case (j) and predicting moving from RV and movable from BEV dropped sharply, which confirms that each view suited its task.

\subsection{Qualitative Study}
\label{subsec:qualitative_study}

Fig.~\ref{fig:qualitative} compares the predictions of LoRa-MOS with those of existing methods over a near-to-intermediate field (0-30m) and a far-field (30-50m) scenario, together with the per-model precision, recall, and F1 score for each region.

In the near-to-intermediate field, LMNet exhibits shadow artifacts as shown in (a), where the boundary of the shadow cast behind a moving object is mistaken for motion, an inherent distortion of the RV projection.
Similarly, MF-MOS produces clear false positives on static structures (b), which decreased its precision to 0.804.
For 4DMOS, the limited resolution of voxelization often breaks precise instance-level segmentation (c) and thus achieved the lowest near-field F1 score of 0.767.

In the case of StreamMOS, mispredictions in several early frames propagate to later frames through its memory mechanism and reappear at the same locations, as observed in (d), although it still reached the highest near-field F1 score of 0.904.
LoRa-MOS shows only occasional false positives (e) and attains the highest near-field recall of 0.870.

In the far-field, the lower part of a moving object can blend into the ground, as in (f).
In the feature map shown in Fig.~\ref{fig:generalization_qual_comparison}, the ground itself activated faintly as moving, which blurred such object boundaries.
Even so, as shown in (g), LoRa-MOS is the only model to segment far-field objects beyond 30m that the others miss under physical sparsity.
It recorded the highest precision (0.844) and F1 score (0.786) while staying within 0.003 of the best recall.
Thus, its gain resulted from suppressing false positives rather than over-predicting motion.

These results show that the LogBEV warp and RBL together restore the representation power of long-range observations, helping the model overcome physical limitations.

\subsection{Hyperparameter for Logarithmic Warping}
\label{subsec:hyperparameter_warping}

Fig.~\ref{fig:warp_factor}(b)-(d) apply the LogBEV warp to an example LiDAR scan for several values of $\omega$.
The parameter $\omega$ involves a trade-off in warping strength: a small $\omega$ over-compresses the near-field into a nearly empty core, whereas a large $\omega$ warps too weakly and approaches an unwarped grid.
Reading the IDW-IoU in panel (f), the intermediate $\omega=5$ attained the highest value and was used in all experiments.
It also exceeded the unwarped grid (a) and the exact sqrt-log map (e).
Thus, neither skipping the warp nor compressing more strongly yielded further far-field gain.

\section{Conclusion and Future Work}\label{sec:conclusion}
We presented LoRa-MOS, a far-field robust MOS framework that combines LogBEV, RBL, and a view assignment pairing an RV movable branch with a BEV moving branch.
Experiments show robust far-field performance on SemanticKITTI, where LoRa-MOS attained the highest IDW-IoU among all published standalone methods together with stable generalization to Apollo within a single framework.
RBL proved effective across the ranges we evaluated.
Whether it can still converge stably when far-field points become extremely scarce remains to be investigated in future research with a dataset constructed for such severe conditions.

\bibliographystyle{IEEEtran}
\bibliography{references}

\end{document}